\documentclass[11pt]{article}

\usepackage[final]{acl}

\usepackage{times}
\usepackage{latexsym}

\usepackage[T1]{fontenc}

\usepackage[utf8]{inputenc}

\usepackage{microtype}

\usepackage{inconsolata}

\usepackage{graphicx}
\usepackage{booktabs}
\usepackage{multirow}
\usepackage{amsmath}
\usepackage{fancyvrb}
\usepackage{listings} 
\usepackage{xcolor}
\usepackage{cleveref}
\usepackage{adjustbox}
\usepackage{ai-usage-card}
\definecolor{ForestGreen}{RGB}{34,139,34}
\newcommand{\wcd}[1]{\textcolor{red}{#1}}   
\newcommand{\crt}[1]{\textcolor{ForestGreen}{#1}}  

\aiProjectName{Do Models Fail to Understand Images, or Do Benchmarks Fail to
Understand Models? Probing Image Utility and Understanding in MNER}
\aiDomain{Information Extraction}
\aiKeyApplication{Multimodal Named Entity Recognition}

\aiContactName{Shakib Yazdani}
\aiContactEmail{shakib.yazdani@uni-goettingen.de}
\aiContactAffiliation{University of Göttingen}

\aiModels{Claude Opus 4.8}

\aiImprovingContent{Claude}

\aiGeneratingCode{Claude}
\aiRefactoringCode{Claude}
\aiComparingCode{Claude}

\aiWhyUse{Writing fast code and setting up experiments}
\aiMitigateErrors{Code review, validating experiments, and results}
\title{Do Models Fail to Understand Images, or Do Benchmarks Fail to Understand Models? Probing Image Utility and Understanding in MNER\vspace{0.25cm}} 

\author{\hspace*{0.3cm}Shakib Yazdani, Bela Gipp, Jan Philip Wahle \\
  University of Göttingen, Germany\\
  \texttt{shakib.yazdani@uni-goettingen.de} \\[1em] 
  \hspace*{0.15cm}
  \begin{tabular}{l@{\hskip 0.5em}l@{\hskip 1em}l}
    \adjustbox{valign=c}{\includegraphics[height=1em]{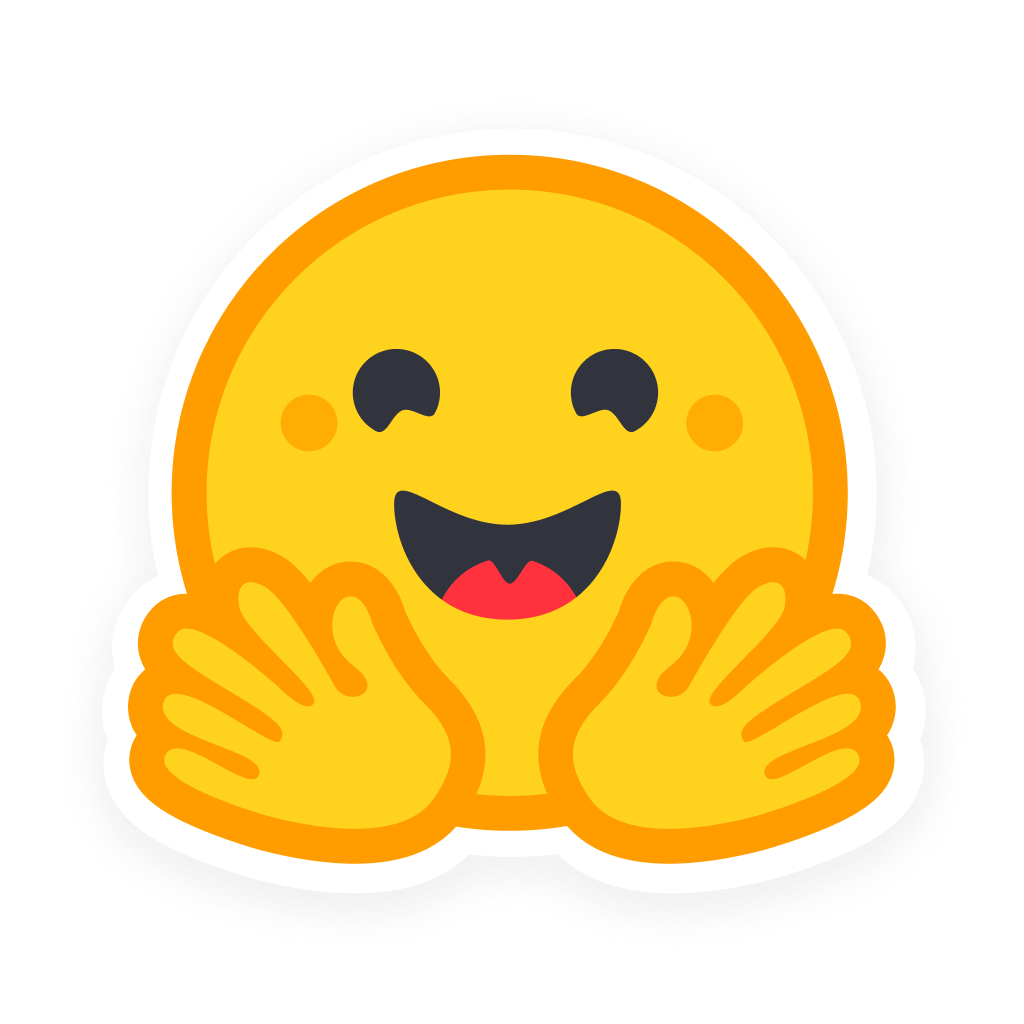}} & Models & \href{https://huggingface.co/collections/shakibyzn/mner-image-probing}{hf.co/collections/shakibyzn/mner-image-probing} \\
    \adjustbox{valign=c}{\includegraphics[height=1em]{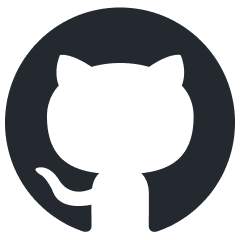}} & Code & \href{https://github.com/gipplab/MNER-image-probing}{github.com/gipplab/MNER-image-probing} \\[1em]
  \end{tabular}
}

\begin{document}
\maketitle
\begin{abstract}

Research on multimodal named entity recognition (MNER) has largely focused on methods for resolving image-text mismatch, often reporting that text-only baselines are not competitive and that multimodal models lack visual understanding. We argue that this conclusion is partly an artifact of task design. We revisit the role of the visual modality using six multimodal large language models (MLLMs), comparing text-only, image-only, and image+text inputs on three datasets. Our results show that images barely affect performance in these textually dense Twitter datasets. Across three popular multimodal benchmarks, namely Twitter15, Twitter17, and MNER-MI, we find that textual examples are usually sufficient to identify entities, and only a small fraction of examples contain images necessary for disambiguation. Replacing an image with a random one leaves model performance essentially unchanged, and image-text fine-tuning improves only marginally over text-only, indicating that models rely on image content far less than assumed. A human study on 500 samples confirms that more than ninety percent of the images are not necessary for MNER, with only a small subset adding signal.

\end{abstract}

\section{Introduction}

Multimodal Named Entity Recognition (MNER) extends the conventional Named Entity Recognition (NER) task by adding visual information to text, in which images can help disambiguate entities that cannot be accurately identified from text alone \citep{moon-etal-2018-multimodal}. For example, consider an image showing three women at a basketball court, with one of them wearing a blue jersey labelled `Olivia.' The accompanying text states, `My friend with the blue shirt scored the winning basket today.' From the text alone, the person referred to as `my friend' cannot be identified as a named entity. MNER has been largely studied on the Twitter15~\citep{3504035.3504731} and Twitter17~\citep{lu-etal-2018-visual} benchmarks, which use multimodal tweets collected from Twitter/X during 2014--2015 and 2016--2017, respectively.

\begin{figure}[t]\centering
\includegraphics[width=\columnwidth]{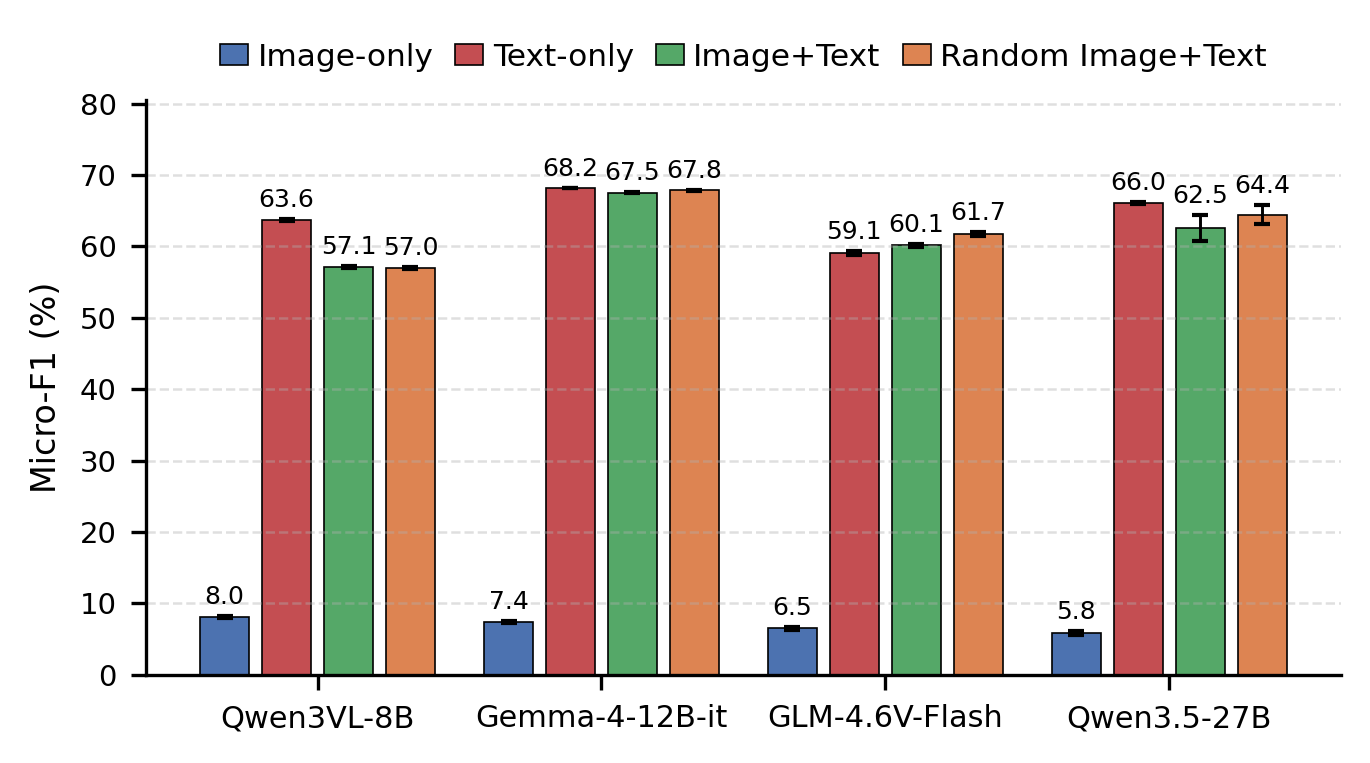}
\caption{An example of the limited role of images in MNER on Twitter15 across four input conditions.}
\label{fig:intro_fig}
\end{figure}

Existing MNER research treats the image-text mismatch as the central problem limiting model performance~\citep{xu-etal-2025-enhancing, ZENG2024124867}. Nevertheless, the extent to which the visual modality contributes to MNER remains unclear. \citet{chen-etal-2021-images} showed that existing image-text fusion methods provide only marginal improvements over strong text-only models, largely due to weak alignment between images and text. Although it was not their primary focus, \citet{wang-etal-2022-ita} also observed that the performance gap between text-only and image-text settings is relatively small. These findings are commonly read as a model limitation, and better architectures or fusion could close the gap. After inspecting three commonly used datasets, we hypothesize that (i) for most instances, the image is not necessary to disambiguate entities and has little visual signal for any model to exploit; and (ii) even where the image is informative, current models use its content only partially. 

In this study, we evaluate six open MLLMs under image-only, text-only, text+image, and text+random image inputs, where the original image is replaced by a random one (\Cref{sec:main}). \Cref{fig:intro_fig} shows the key results of this study. Image+text prompting yields little to no improvement over text-only prompting; moreover, replacing the original image with a random one changes predictions little, indicating that models are largely insensitive to image content. We further show that neither explicitly prompting the model to rely on the image nor fine-tuning on image+text pairs improves over the text-only setting. Finally, we conduct a human study annotating 500 Twitter15 samples for rating how necessary the image is to perform the MNER task, and contrast this human-perceived utility with actual MLLM behavior on the same samples (\Cref{sec:human_study}).
Overall, our experiments demonstrate that both benchmark redundancy and model under-utilization contribute to the observed behavior.

\section{Related Work}

Most MNER research attributes the limited gains from visual input to shortcomings in multimodal models. Prior work, therefore, improves image-text alignment and fusion~\citep{lu-etal-2018-visual,ZENG2024124867,10.1145/3583780.3614975} or suppresses irrelevant and mismatched visual information~\citep{Sun_Wang_Zhang_Su_Weng_2021,xu-etal-2025-enhancing}, assuming that the images contain task-relevant evidence that models fail to understand. Yet, multimodal fusion does not necessarily outperform text-only systems, though compared across different base models~\citep{chen-etal-2021-images}, the text-only view of \citet{wang-etal-2022-ita} is on par with its image--text counterpart, and the strongest MNER systems represent images as text or forgo cross-modal interaction entirely~\citep{li-etal-2023-prompting,li-etal-2024-llms}. Outside MNER, many samples in MLLM benchmarks require no image at all~\citep{NEURIPS2024_2f8ee6a3}. In response, grounded and multi-image variants redesign the task so that images become indispensable~\citep{yu-etal-2023-grounded,huang-etal-2024-mner}, and concurrent work observes unimodal shortcuts in MLLMs on grounded MNER~\citep{ma2026beyond}. The MNER benchmarks themselves, however, have not been audited in this way. Our work fills this gap and finds that images in popular datasets are often redundant or irrelevant. In most cases, text alone is sufficient, and images provide necessary disambiguating information only in a small number of instances.

\section{Experimental Setup}

\paragraph{Prompting.} We instruct each model to return entities using a structured \texttt{[entity name, entity type]} template. We use similarity-based few-shot prompting. For each test instance, we retrieve the top-3 most similar training examples using Sentence Transformer\footnote{\textit{sentence-transformers/all-MiniLM-L6-v2}}~\citep{NEURIPS2020_3f5ee243,reimers-gurevych-2019-sentence}.
Additionally, we include self-consistency decoding~\citep{wang2023selfconsistency} with majority voting across three random seeds \cite{kaesberg-etal-2025-voting}. We obtain predictions using
vLLM's structured-output configuration (\Cref{app:struct_output}) with each model's default
sampling parameters. The exact prompt template and per-model generation parameters are provided in \Cref{app:prompts,app:decoding}.

\paragraph{Datasets.} We use three widely adopted MNER datasets: Twitter15~\citep{3504035.3504731}, containing 8,257 examples, and Twitter17~\citep{lu-etal-2018-visual}, containing 4,819 examples. Both datasets consist of instances with exactly one image per instance. We also use MNER-MI~\citep{huang-etal-2024-mner}, which contains 8,576 examples, with each instance comprising between two and four images. All three datasets consist of text-image pairs, where the image may or may not be related to the accompanying text. The texts may contain zero or more named entities, which are categorized into four types: Person (PER), Organization (ORG), Location (LOC), and Others (MISC). Detailed statistics for each dataset are provided in~\Cref{tab:dataset_stats}.

\paragraph{Models.} We use six open-weight multimodal models of three families: Gemma (Gemma-4-E4B-it and Gemma-4-12B-it)~\citep{gemmateam2026gemma4}, Qwen3.5 (4B and 27B)~\citep{qwen3.5}, and Qwen3-VL-8B-Instruct~\citep{qwen3technicalreport}, and GLM-4.6V-Flash~\citep{vteam2025glm45vglm41vthinkingversatilemultimodal} (see~\Cref{app:model_card} for more details on models).

\section{Experiments and Results}

\begin{table*}[t]\centering\small\setlength{\tabcolsep}{4pt}
\begin{tabular}{ll cc cc cc}
\toprule
& & \multicolumn{2}{c}{Image} & \multicolumn{2}{c}{Text} & \multicolumn{2}{c}{Image+Text}\\
\cmidrule(lr){3-4}\cmidrule(lr){5-6}\cmidrule(lr){7-8}
Data & Model & Few-shot & Self-cons. & Few-shot & Self-cons. & Few-shot & Self-cons.\\
\midrule
\multirow{6}{*}{Twitter15}
  & GLM-4.6V-Flash & $6.5_{\pm0.2}$ & $6.6$ & $59.1_{\pm0.3}$ & $60.2$ & $60.1_{\pm0.2}$ & $\mathbf{61.2}$ \\
  & Qwen3-VL-8B & $8.0_{\pm0.1}$ & $8.3$ & $63.6_{\pm0.1}$ & $\mathbf{63.7}$ & $57.1_{\pm0.1}$ & $57.1$ \\
  & Qwen3.5-27B & $5.8_{\pm0.3}$ & $6.7$ & $66.0_{\pm0.1}$ & $\mathbf{66.8}$ & $62.5_{\pm1.8}$ & $66.7$ \\
  & Qwen3.5-4B & $4.6_{\pm0.1}$ & $5.9$ & $55.4_{\pm1.1}$ & $62.3$ & $49.2_{\pm0.5}$ & $\mathbf{62.8}$ \\
  & Gemma-4-12B-it & $7.4_{\pm0.1}$ & $8.1$ & $68.2_{\pm0.0}$ & $\mathbf{68.2}$ & $67.5_{\pm0.1}$ & $67.7$ \\
  & Gemma-4-E4B-it & $5.1_{\pm0.3}$ & $5.2$ & $66.2_{\pm0.5}$ & $\mathbf{67.4}$ & $63.3_{\pm0.3}$ & $65.7$ \\
\midrule
\multirow{6}{*}{Twitter17}
  & GLM-4.6V-Flash & $11.4_{\pm0.4}$ & $11.7$ & $80.0_{\pm0.1}$ & $\mathbf{80.8}$ & $78.2_{\pm0.4}$ & $79.4$ \\
  & Qwen3-VL-8B & $17.9_{\pm0.2}$ & $17.9$ & $\mathbf{77.3}_{\pm0.2}$ & $77.2$ & $69.7_{\pm0.4}$ & $69.8$ \\
  & Qwen3.5-27B & $9.9_{\pm1.6}$ & $10.5$ & $82.5_{\pm0.2}$ & $\mathbf{83.0}$ & $77.0_{\pm1.4}$ & $80.3$ \\
  & Qwen3.5-4B & $8.7_{\pm0.9}$ & $10.4$ & $69.0_{\pm0.9}$ & $77.6$ & $64.1_{\pm0.7}$ & $\mathbf{77.8}$ \\
  & Gemma-4-12B-it & $11.8_{\pm0.8}$ & $12.8$ & $82.3_{\pm0.3}$ & $\mathbf{82.6}$ & $81.9_{\pm0.3}$ & $82.0$ \\
  & Gemma-4-E4B-it & $6.9_{\pm0.2}$ & $6.5$ & $79.8_{\pm0.8}$ & $\mathbf{81.2}$ & $77.9_{\pm0.8}$ & $80.0$ \\
\midrule
\multirow{6}{*}{MNER-MI}
  & GLM-4.6V-Flash & $5.2_{\pm0.3}$ & $5.5$ & $74.9_{\pm0.1}$ & $\mathbf{75.6}$ & $73.0_{\pm0.4}$ & $74.3$ \\
  & Qwen3-VL-8B & $4.5_{\pm0.1}$ & $4.7$ & $\mathbf{72.3}_{\pm0.2}$ & $72.1$ & $53.9_{\pm0.3}$ & $54.1$ \\
  & Qwen3.5-27B & $3.7_{\pm0.3}$ & $3.9$ & $\mathbf{78.1}_{\pm0.6}$ & $77.7$ & $65.0_{\pm1.3}$ & $68.2$ \\
  & Qwen3.5-4B & $2.8_{\pm0.3}$ & $3.8$ & $58.8_{\pm5.3}$ & $\mathbf{67.8}$ & $50.7_{\pm3.9}$ & $64.4$ \\
  & Gemma-4-12B-it & $3.8_{\pm0.1}$ & $4.6$ & $\mathbf{76.8}_{\pm0.2}$ & $76.7$ & $68.6_{\pm0.6}$ & $68.4$ \\
  & Gemma-4-E4B-it & $2.5_{\pm0.3}$ & $2.8$ & $76.0_{\pm0.8}$ & $\mathbf{76.7}$ & $66.6_{\pm0.9}$ & $71.2$ \\
\bottomrule
\end{tabular}
\caption{Micro-F1 (\%) on Twitter15, Twitter17, and MNER-MI test sets by query modality (Image, Text, Image+Text): few-shot (mean$\pm$std over 3 seeds) and its 3-seed self-consistency majority vote. Best per row in \textbf{bold}.}
\label{tab:main}
\end{table*}

\subsection{Main Results}
\label{sec:main}
To understand the influence of visual input on models performing the MNER task, we first present model results by query modality (image-only, text-only, and text+image).

\paragraph{Results.} \Cref{tab:main} reports the micro-F1 on the Twitter15, Twitter17, and MNER-MI datasets. We report results obtained with few-shot prompting ($n=3$) and self-consistency prompting. Overall, we observe that MLLMs prompted with text alone outperform their counterparts prompted with image-text pairs. One possible explanation is that most images provide little additional disambiguating information. Another likely explanation is that Twitter's microblogging-style text is particularly informative, often containing @user handles and \#hashtags, making text alone sufficient for entity recognition.

Notably, image-only prompting causes a sharp performance drop on all three datasets (e.g., $66.8 \rightarrow 6.7$ for Qwen3.5-27B on Twitter15), and this pattern is consistent across all models, indicating that images alone are insufficient for achieving strong MNER baselines. We further find that self-consistency improves model performance over few-shot prompting, with the largest gain observed for \texttt{Qwen3.5-4B}, raising micro-F1 from $50.7$ to $64.4$ on MNER-MI.

We also conduct an instance-level analysis of the cases in which image-text inputs outperform text-only inputs (not shown here but in \Cref{tab:mm_better_per_model}). We observe that prompting with image-text inputs improves over text-only prompting in at most $18.8\%$ of samples across three datasets, suggesting that visual information can enhance MNER performance if examples are constructed beneficially.

As an additional ablation to demonstrate the missing utility of visual examples in Twitter15 and Twitter17, we replace each image with a randomly selected image from the same test set while keeping the corresponding tweet and gold label unchanged. The results show only a marginal drop in few-shot performance using random images (about 1--2 micro-F1 points, not shown here but in \Cref{tab:random}). This suggests that models may rely little on visual input, consistent with the ``Blind Faith in Text'' phenomenon~\citep{Deng_2025_CVPR}, or that the images are largely redundant for the task (as we will show further in \Cref{sec:human_study}). As the following experiments will demonstrate, the limited benefit of images cannot be explained by weak image-text alignment alone.

\subsection{Human Study}
\label{sec:human_study}

To assess the visual modality, we randomly sample 500 examples from the Twitter15 test set for human annotation. Four annotators independently label each sample as either \textit{Necessary} or \textit{Not Necessary} to perform the NER task. An image is labeled \textit{Necessary} if it is required to correctly identify or disambiguate at least one entity, that is, if the text is not sufficient to determine the entity or its type. Full annotation guidelines are in \Cref{app:annotation}.

\begin{table}[t]\centering\small
\setlength{\tabcolsep}{6pt}
\begin{tabular}{l rr}
\toprule
Annotator & Necessary & Not necessary \\
\midrule
A1 & 42 & 458 \\
A2 & 5  & 495 \\
A3 & 35 & 465 \\
A4 & 26 & 474 \\
\midrule
Majority & 14 & 486 \\
\bottomrule
\end{tabular}
\caption{Per-annotator label counts on the 500 annotated Twitter15 test samples.
Majority is the label chosen by at least three of the four annotators.}
\label{tab:annot_counts}
\end{table}

\paragraph{Results.}

Human annotation agreement is fair (Fleiss' $\kappa = 0.28$), which reflects the label imbalance and the subjective nature of the task, with annotators marking the image as unnecessary in 92--99\% of cases (\Cref{tab:annot_counts}). Since $\kappa$ is deflated under such imbalance, we also report multi-rater Gwet's AC1, which accounts for it (AC1 $= 0.92$). Each sample receives the majority label (at least three of four annotators), giving 14 \textit{Necessary} and 486 \textit{Not Necessary} samples.
\Cref{tab:human} compares text-only and image+text inputs on the manually annotated \textit{Necessary} and \textit{Not Necessary} subsets of Twitter15. Text-only is best for 5 out of six models on the \textit{Not Necessary} subset and for five of the six on the \textit{Necessary} subset. In other words, text-only outperforms image+text in most cases and is at best on par with it for the remaining ones, even where a human judged it necessary to disambiguate the entities. A likely explanation is that current MLLMs already encode enough knowledge to identify most entities from the text alone. Even in the \textit{Necessary} cases, they reach strong performance without the image, which limits the added value of the visual modality and, in some cases, introduces noise. We present a qualitative analysis of these cases in~\Cref{app:qualitative}.

\begin{table}[!t]\centering\small\setlength{\tabcolsep}{4pt}
\resizebox{\columnwidth}{!}{%
\begin{tabular}{l cc cc}
\toprule
& \multicolumn{2}{c}{Necessary ($n{=}14$)} & \multicolumn{2}{c}{Not necessary ($n{=}486$)}\\
\cmidrule(lr){2-3}\cmidrule(lr){4-5}
Model & Text & Image+Text & Text & Image+Text\\
\midrule
GLM-4.6V-Flash & $48.0_{\pm0.7}$ & $\mathbf{51.7}_{\pm1.5}$ & $59.9_{\pm0.5}$ & $\mathbf{60.2}_{\pm1.0}$ \\
Qwen3-VL-8B & $\mathbf{46.2}_{\pm0.0}$ & $45.4_{\pm0.7}$ & $\mathbf{62.6}_{\pm0.3}$ & $57.3_{\pm0.2}$ \\
Qwen3.5-27B & $\mathbf{46.1}_{\pm4.6}$ & $45.1_{\pm6.5}$ & $\mathbf{65.5}_{\pm0.3}$ & $63.6_{\pm2.8}$ \\
Qwen3.5-4B & $\mathbf{36.0}_{\pm3.7}$ & $27.5_{\pm7.5}$ & $\mathbf{56.4}_{\pm1.6}$ & $49.5_{\pm0.6}$ \\
Gemma-4-12B-it & $\mathbf{43.8}_{\pm7.1}$ & $36.7_{\pm3.0}$ & $\mathbf{67.7}_{\pm0.0}$ & $66.8_{\pm0.4}$ \\
Gemma-4-E4B-it & $\mathbf{53.5}_{\pm4.0}$ & $49.6_{\pm0.7}$ & $\mathbf{65.8}_{\pm1.1}$ & $62.7_{\pm1.0}$ \\
\bottomrule
\end{tabular}}
\caption{Human case study on 500 Twitter15 test tweets annotated by four annotators (majority vote): few-shot text-only vs.\ image+text micro-F1 (mean$\pm$std over 3 seeds). Better modality per subset in \textbf{bold}.}
\label{tab:human}
\end{table}

\subsection{Visual Model Prompting}
\label{sec:steering}

To analyze whether different weighting of each modality helps it to better exploit visual information, we perform different prompting ablations. Our line of thought is that if the image carries a useful signal, then guiding the model to rely on it, especially in a selective way that uses the image only for entities mentioned in the text, should improve performance. But if most images are irrelevant, forcing the model to prioritize the image over the text should degrade performance. Inspired by \citet{pmlr-v202-shi23a} on the distractibility of LLMs and \citet{wang-etal-2025-audio} on priority and self-aware prompting for debiasing text bias in audio-language models, we consider three prompt-based techniques: \textit{image-priority prompting} instructs the model to prioritize the image over the text, \textit{self-aware prompting} warns it to resist over-relying on the textual input, and \textit{selective prompting} instructs it to use the image only to disambiguate entities already mentioned in the text. Full prompts are given in~\Cref{app:prompts}.

\begin{figure}[t]\centering
\includegraphics[width=\columnwidth]{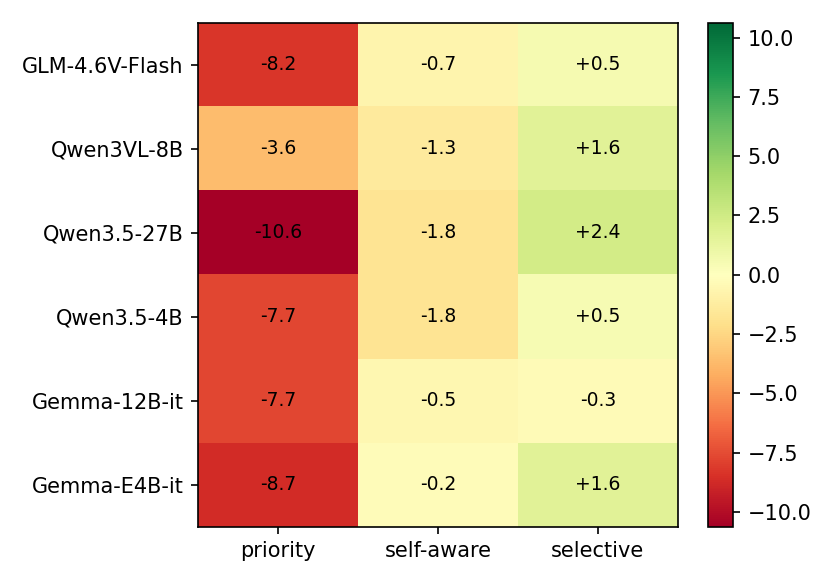}
\caption{Per-model change in micro-F1 (mean over 3 seeds) of each prompt-based intervention relative to image+text prompting on Twitter15.}
\label{fig:judge_heatmap}

\label{fig:heatmap}
\end{figure}

\paragraph{Results.} 
\Cref{fig:heatmap} reports the change in micro-F1 (averaged over three seeds) of each prompt-based intervention relative to the image+text baseline on Twitter15. \textit{Image-priority prompting} degrades performance for every model, from $-3.6$ for Qwen3VL-8B to $-10.6$ for Qwen3.5-27B. This indicates that forcing the model to over-attend to the image is harmful, most likely because the majority of images are irrelevant to the entities, so prioritizing them injects noise. \textit{Self-aware prompting} also lowers performance across all models, although by a consistently smaller margin (at most $-1.8$). In contrast, \textit{selective prompting} improves 5 of the 6 models, but the gains are small (at most $+2.4$, and negative for one model). The limited size of these improvements indicates that images actually help disambiguate entities in only a few cases.

\subsection{Supervised Fine-tuning}
\label{sec:sft}

We investigate whether supervised fine-tuning (SFT) helps models exploit visual
information. We reason that if the image carries substantial signal,
then fine-tuning on text alone and fine-tuning on image-text pairs should differ
clearly in performance. We fine-tune Qwen3.5-4B with Low-Rank Adaptation (LoRA)
\citep{hu2022lora} using a rank of $64$, training for three epochs on Twitter15.
Full details of the LoRA setup are given in~\Cref{app:sft_details}.

\begin{table}[t]\centering\small
\setlength{\tabcolsep}{6pt}
\resizebox{0.99\linewidth}{!}{%
\begin{tabular}{l cc cc}
\toprule
 & \multicolumn{2}{c}{Twitter15} & \multicolumn{2}{c}{Twitter17} \\
\cmidrule(lr){2-3}\cmidrule(lr){4-5}
Entity  & Text & Image+Text & Text & Image+Text \\
\midrule
LOC     & $84.2_{\pm0.2}$ & $84.4_{\pm0.1}$ & $89.1_{\pm1.1}$ & $89.1_{\pm0.5}$ \\
MISC    & $52.3_{\pm0.9}$ & $51.8_{\pm0.8}$ & $77.8_{\pm1.6}$ & $76.5_{\pm1.1}$ \\
ORG     & $68.0_{\pm0.9}$ & $68.2_{\pm0.2}$ & $86.3_{\pm0.5}$ & $87.7_{\pm0.2}$ \\
PER     & $87.7_{\pm0.3}$ & $88.3_{\pm0.2}$ & $94.7_{\pm0.2}$ & $95.0_{\pm0.1}$ \\
\midrule
Overall & $78.3_{\pm0.4}$ & $78.6_{\pm0.2}$ & $89.6_{\pm0.4}$ & $89.9_{\pm0.1}$ \\
\bottomrule
\end{tabular}}
\caption{Micro-F1 (\%) of LoRA-finetuned Qwen3.5-4B on Twitter15 and Twitter17 for Text-only vs.\ Image+Text fine-tuning. Across runs standard deviation in subscripts.}
\label{tab:sft}
\end{table}

\paragraph{Results.}
\Cref{tab:sft} shows that fine-tuning on text alone and fine-tuning on image-text pairs
yield almost identical results. Adding the image raises micro-F1 from $78.3$ to $78.6$ on
Twitter15 and from $89.6$ to $89.9$ on Twitter17, a gain of only $0.3$ points on both
datasets. Per-type differences are similarly small. The largest are on Twitter17, where
ORG improves by $1.4$ points, and MISC drops by $1.3$ points. Overall, these results support
our hypothesis that the images in Twitter15 and Twitter17 carry little information beyond
the text. For all but a few tweets, the image is mostly redundant for entity recognition. We additionally report
results for LoRA fine-tuned Gemma-4-12B-it in \Cref{app:sft_gemma4}.

\subsection{Image Utility Before and After SFT}
\label{sec:adds_analysis}

To further disentangle benchmark redundancy from model limitations, we investigate whether fine-tuning helps MLLMs exploit visual information when humans judge it to be necessary for entity recognition. If models learn to use complementary visual information through fine-tuning, we would expect larger multimodal gains on the \textit{Necessary} subset than on the \textit{Not Necessary} subset.

\paragraph{Results.}
\Cref{tab:human_sft} compares text-only and image+text inputs for tweets that annotators judged to require images and for the remaining tweets. Under few-shot prompting, both models perform better without images on both subsets, including the \textit{Necessary} tweets, where images should matter most (Qwen3.5-4B drops from $36.0$ to $27.5$ and Gemma-4-12B-it from $43.8$ to $36.7$). LoRA fine-tuning improves scores on both subsets. Specifically, on \textit{Not necessary} tweets, the two input settings score within one point of each other, while on \textit{Necessary} tweets, image+text performs slightly better ($+1.1$ and $+1.7$). Overall, these results suggest that MLLMs do not effectively use images to resolve ambiguity. Although our fine-tuning results are consistent with images providing little additional information, they do not rule out the possibility that the observed effects stem from weak image-text alignment.

\begin{table}[t]\centering\small\setlength{\tabcolsep}{4pt}
\resizebox{\columnwidth}{!}{%
\begin{tabular}{ll cc cc}
\toprule
& & \multicolumn{2}{c}{Necessary ($n{=}14$)} & \multicolumn{2}{c}{Not necessary ($n{=}486$)}\\
\cmidrule(lr){3-4}\cmidrule(lr){5-6}
Model & Setting & Text & Image+Text & Text & Image+Text\\
\midrule
\multirow{2}{*}{Qwen3.5-4B}
 & Few-shot & $\mathbf{36.0}_{\pm3.7}$ & $27.5_{\pm7.5}$          & $\mathbf{56.4}_{\pm1.6}$ & $49.5_{\pm0.6}$ \\
 & LoRA     & $66.7_{\pm5.1}$          & $\mathbf{67.8}_{\pm4.4}$ & $77.2_{\pm0.2}$          & $\mathbf{77.3}_{\pm1.1}$ \\
\midrule
\multirow{2}{*}{Gemma-4-12B-it}
 & Few-shot & $\mathbf{43.8}_{\pm7.1}$ & $36.7_{\pm3.0}$          & $\mathbf{67.7}_{\pm0.0}$ & $66.8_{\pm0.4}$ \\
 & LoRA     & $69.1_{\pm2.7}$          & $\mathbf{70.8}_{\pm2.3}$ & $\mathbf{77.3}_{\pm0.4}$ & $76.6_{\pm0.6}$ \\
\bottomrule
\end{tabular}}
\caption{Human case study on 500 Twitter15 test tweets: micro-F1 (\%) of text-only vs.\ image+text input before (few-shot) and after LoRA fine-tuning. Better modality per subset in \textbf{bold}.}
\label{tab:human_sft}
\end{table}

\section{Conclusion}

In this paper, we systematically studied the role of the visual modality in MNER using MLLMs. We evaluated six MLLMs under text-only, image-only, image+text, and random-image+text settings across Twitter15, Twitter17, and MNER-MI datasets. Our experiments show that text-only examples are sufficient to solve the task, in some cases, even outperform image+text inputs. Comparing text-only and image-text supervised fine-tuning, we find that fine-tuning with image-text pairs yields only marginal gains over text alone, and our human analysis confirms that text remains the primary source of information for MNER. Overall, our results consistently show that images contribute little in the tested datasets. We attribute this behavior to two complementary factors: redundancy between images and their accompanying text at the benchmark level, and the limited ability of MLLMs to effectively exploit the visual information that images do provide.

\section*{Acknowledgments}
This work was supported by the Lower Saxony Ministry for Science and Culture (MWK) through the grant ``KI in Museen'' (11-76251-2050/2025, ZN4747).

\section*{Limitations}

\paragraph{Limits to the Twitter domain}
Our experiments show that the limited benefit of images cannot be explained solely
by weak image--text alignment. However, all three datasets we study, Twitter15,
Twitter17, and MNER-MI, consist of English posts from Twitter, so our conclusions
are drawn from a single platform and a single language.

\paragraph{Human study}
Our human case study covers 500 examples from the Twitter15 test set, each labeled
by four annotators. Because annotators rarely judged the image to be necessary,
only 14 examples receive a \textit{Necessary} majority label, which limits the
statistical power of comparisons on this subset. Agreement is also only fair
(Fleiss' $\kappa = 0.28$), reflecting how subjective it is to decide whether an
image is needed to identify an entity. We did not annotate Twitter17 or MNER-MI.
MNER-MI in particular pairs each post with several images, so judging necessity
there would require assessing each image as well as their combination.

\bibliography{custom}

@article{gemmateam2026gemma4,
  title         = {Gemma 4 Technical Report},
  author        = {{Gemma Team}},
  year          = {2026},
  journal       = {arXiv preprint arXiv:2607.02770},
  eprint        = {2607.02770},
  archivePrefix = {arXiv},
  primaryClass  = {cs.CL},
  url           = {https://arxiv.org/abs/2607.02770}
}

@misc{vteam2025glm45vglm41vthinkingversatilemultimodal,
      title={GLM-4.5V and GLM-4.1V-Thinking: Towards Versatile Multimodal Reasoning with Scalable Reinforcement Learning}, 
      author={Wenyi Hong and Wenmeng Yu and Xiaotao Gu and Guo Wang and Guobing Gan and Haomiao Tang and Jiale Cheng and Ji Qi and Junhui Ji and Lihang Pan and Shuaiqi Duan and Weihan Wang and Yan Wang and Yean Cheng and Zehai He and Zhe Su and Zhen Yang and Ziyang Pan and Aohan Zeng and Baoxu Wang and Bin Chen and Boyan Shi and Changyu Pang and Chenhui Zhang and Da Yin and Fan Yang and Guoqing Chen and Jiazheng Xu and Jiale Zhu and Jiali Chen and Jing Chen and Jinhao Chen and Jinghao Lin and Jinjiang Wang and Junjie Chen and Leqi Lei and Letian Gong and Leyi Pan and Mingdao Liu and Mingde Xu and Mingzhi Zhang and Qinkai Zheng and Sheng Yang and Shi Zhong and Shiyu Huang and Shuyuan Zhao and Siyan Xue and Shangqin Tu and Shengbiao Meng and Tianshu Zhang and Tianwei Luo and Tianxiang Hao and Tianyu Tong and Wenkai Li and Wei Jia and Xiao Liu and Xiaohan Zhang and Xin Lyu and Xinyue Fan and Xuancheng Huang and Yanling Wang and Yadong Xue and Yanfeng Wang and Yanzi Wang and Yifan An and Yifan Du and Yiming Shi and Yiheng Huang and Yilin Niu and Yuan Wang and Yuanchang Yue and Yuchen Li and Yutao Zhang and Yuting Wang and Yu Wang and Yuxuan Zhang and Zhao Xue and Zhenyu Hou and Zhengxiao Du and Zihan Wang and Peng Zhang and Debing Liu and Bin Xu and Juanzi Li and Minlie Huang and Yuxiao Dong and Jie Tang},
      year={2025},
      eprint={2507.01006},
      archivePrefix={arXiv},
      primaryClass={cs.CV},
      url={https://arxiv.org/abs/2507.01006}, 
}

@misc{qwen3.5,
    title  = {{Qwen3.5}: Towards Native Multimodal Agents},
    author = {{Qwen Team}},
    month  = {February},
    year   = {2026},
    url    = {https://qwen.ai/blog?id=qwen3.5}
}

@misc{qwen3technicalreport,
      title={Qwen3 Technical Report}, 
      author={{Qwen Team}},
      year={2025},
      eprint={2505.09388},
      archivePrefix={arXiv},
      primaryClass={cs.CL},
      url={https://arxiv.org/abs/2505.09388}, 
}

@inproceedings{lu-etal-2018-visual,
    title = "Visual Attention Model for Name Tagging in Multimodal Social Media",
    author = "Lu, Di  and
      Neves, Leonardo  and
      Carvalho, Vitor  and
      Zhang, Ning  and
      Ji, Heng",
    editor = "Gurevych, Iryna  and
      Miyao, Yusuke",
    booktitle = "Proceedings of the 56th Annual Meeting of the Association for Computational Linguistics (Volume 1: Long Papers)",
    month = jul,
    year = "2018",
    address = "Melbourne, Australia",
    publisher = "Association for Computational Linguistics",
    url = "https://aclanthology.org/P18-1185/",
    doi = "10.18653/v1/P18-1185",
    pages = "1990--1999"
}

@inproceedings{3504035.3504731,
author = {Zhang, Qi and Fu, Jinlan and Liu, Xiaoyu and Huang, Xuanjing},
title = {Adaptive co-attention network for named entity recognition in tweets},
year = {2018},
isbn = {978-1-57735-800-8},
publisher = {AAAI Press},
booktitle = {Proceedings of the Thirty-Second AAAI Conference on Artificial Intelligence and Thirtieth Innovative Applications of Artificial Intelligence Conference and Eighth AAAI Symposium on Educational Advances in Artificial Intelligence},
articleno = {696},
numpages = {8},
location = {New Orleans, Louisiana, USA},
series = {AAAI'18/IAAI'18/EAAI'18}
}

@inproceedings{
wang2023selfconsistency,
title={Self-Consistency Improves Chain of Thought Reasoning in Language Models},
author={Xuezhi Wang and Jason Wei and Dale Schuurmans and Quoc V Le and Ed H. Chi and Sharan Narang and Aakanksha Chowdhery and Denny Zhou},
booktitle={The Eleventh International Conference on Learning Representations },
year={2023},
url={https://openreview.net/forum?id=1PL1NIMMrw}
}

@inproceedings{reimers-gurevych-2019-sentence,
    title = "Sentence-{BERT}: Sentence Embeddings using {S}iamese {BERT}-Networks",
    author = "Reimers, Nils  and
      Gurevych, Iryna",
    editor = "Inui, Kentaro  and
      Jiang, Jing  and
      Ng, Vincent  and
      Wan, Xiaojun",
    booktitle = "Proceedings of the 2019 Conference on Empirical Methods in Natural Language Processing and the 9th International Joint Conference on Natural Language Processing (EMNLP-IJCNLP)",
    month = nov,
    year = "2019",
    address = "Hong Kong, China",
    publisher = "Association for Computational Linguistics",
    url = "https://aclanthology.org/D19-1410/",
    doi = "10.18653/v1/D19-1410",
    pages = "3982--3992"
}

@inproceedings{NEURIPS2020_3f5ee243,
 author = {Wang, Wenhui and Wei, Furu and Dong, Li and Bao, Hangbo and Yang, Nan and Zhou, Ming},
 booktitle = {Advances in Neural Information Processing Systems},
 editor = {H. Larochelle and M. Ranzato and R. Hadsell and M.F. Balcan and H. Lin},
 pages = {5776--5788},
 publisher = {Curran Associates, Inc.},
 title = {MiniLM: Deep Self-Attention Distillation for Task-Agnostic Compression of Pre-Trained Transformers},
 url = {https://proceedings.neurips.cc/paper_files/paper/2020/file/3f5ee243547dee91fbd053c1c4a845aa-Paper.pdf},
 volume = {33},
 year = {2020}
}

@inproceedings{xu-etal-2025-enhancing,
    title = "Enhancing Multimodal Named Entity Recognition through Adaptive Mixup Image Augmentation",
    author = "Xu, Bo  and
      Jiang, Haiqi  and
      Wei, Jie  and
      Jing, Hongyu  and
      Du, Ming  and
      Song, Hui  and
      Wang, Hongya  and
      Xiao, Yanghua",
    editor = "Rambow, Owen  and
      Wanner, Leo  and
      Apidianaki, Marianna  and
      Al-Khalifa, Hend  and
      Eugenio, Barbara Di  and
      Schockaert, Steven",
    booktitle = "Proceedings of the 31st International Conference on Computational Linguistics",
    month = jan,
    year = "2025",
    address = "Abu Dhabi, UAE",
    publisher = "Association for Computational Linguistics",
    url = "https://aclanthology.org/2025.coling-main.122/",
    pages = "1802--1812"
}

@InProceedings{pmlr-v202-shi23a,
  title = 	 {Large Language Models Can Be Easily Distracted by Irrelevant Context},
  author =       {Shi, Freda and Chen, Xinyun and Misra, Kanishka and Scales, Nathan and Dohan, David and Chi, Ed H. and Sch\"{a}rli, Nathanael and Zhou, Denny},
  booktitle = 	 {Proceedings of the 40th International Conference on Machine Learning},
  pages = 	 {31210--31227},
  year = 	 {2023},
  editor = 	 {Krause, Andreas and Brunskill, Emma and Cho, Kyunghyun and Engelhardt, Barbara and Sabato, Sivan and Scarlett, Jonathan},
  volume = 	 {202},
  series = 	 {Proceedings of Machine Learning Research},
  month = 	 {23--29 Jul},
  publisher =    {PMLR},
  url = 	 {https://proceedings.mlr.press/v202/shi23a.html}
}

@inproceedings{wang-etal-2025-audio,
    title = "When Audio and Text Disagree: Revealing Text Bias in Large Audio-Language Models",
    author = "Wang, Cheng  and
      Deng, Gelei  and
      Yang, Xianglin  and
      Qiu, Han  and
      Zhang, Tianwei",
    editor = "Christodoulopoulos, Christos  and
      Chakraborty, Tanmoy  and
      Rose, Carolyn  and
      Peng, Violet",
    booktitle = "Proceedings of the 2025 Conference on Empirical Methods in Natural Language Processing",
    month = nov,
    year = "2025",
    address = "Suzhou, China",
    publisher = "Association for Computational Linguistics",
    url = "https://aclanthology.org/2025.emnlp-main.246/",
    doi = "10.18653/v1/2025.emnlp-main.246",
    pages = "4878--4888",
    ISBN = "979-8-89176-332-6"
}

@inproceedings{wang-etal-2022-ita,
    title = "{ITA}: Image-Text Alignments for Multi-Modal Named Entity Recognition",
    author = "Wang, Xinyu  and
      Gui, Min  and
      Jiang, Yong  and
      Jia, Zixia  and
      Bach, Nguyen  and
      Wang, Tao  and
      Huang, Zhongqiang  and
      Tu, Kewei",
    editor = "Carpuat, Marine  and
      de Marneffe, Marie-Catherine  and
      Meza Ruiz, Ivan Vladimir",
    booktitle = "Proceedings of the 2022 Conference of the North American Chapter of the Association for Computational Linguistics: Human Language Technologies",
    month = jul,
    year = "2022",
    address = "Seattle, United States",
    publisher = "Association for Computational Linguistics",
    url = "https://aclanthology.org/2022.naacl-main.232/",
    doi = "10.18653/v1/2022.naacl-main.232",
    pages = "3176--3189"
}

@inproceedings{moon-etal-2018-multimodal,
    title = "Multimodal Named Entity Recognition for Short Social Media Posts",
    author = "Moon, Seungwhan  and
      Neves, Leonardo  and
      Carvalho, Vitor",
    editor = "Walker, Marilyn  and
      Ji, Heng  and
      Stent, Amanda",
    booktitle = "Proceedings of the 2018 Conference of the North {A}merican Chapter of the Association for Computational Linguistics: Human Language Technologies, Volume 1 (Long Papers)",
    month = jun,
    year = "2018",
    address = "New Orleans, Louisiana",
    publisher = "Association for Computational Linguistics",
    url = "https://aclanthology.org/N18-1078/",
    doi = "10.18653/v1/N18-1078",
    pages = "852--860"
}

@article{ZENG2024124867,
title = {ICKA: An instruction construction and Knowledge Alignment framework for Multimodal Named Entity Recognition},
journal = {Expert Systems with Applications},
volume = {255},
pages = {124867},
year = {2024},
issn = {0957-4174},
doi = {https://doi.org/10.1016/j.eswa.2024.124867},
url = {https://www.sciencedirect.com/science/article/pii/S0957417424017342},
author = {Qingyang Zeng and Minghui Yuan and Jing Wan and Kunfeng Wang and Nannan Shi and Qianzi Che and Bin Liu}
}

@inproceedings{10.1145/3583780.3614975,
author = {Bao, Xigang and Tian, Mengyuan and Zha, Zhiyuan and Qin, Biao},
title = {MPMRC-MNER: A Unified MRC framework for Multimodal Named Entity Recognition based Multimodal Prompt},
year = {2023},
isbn = {9798400701245},
publisher = {Association for Computing Machinery},
address = {New York, NY, USA},
url = {https://doi.org/10.1145/3583780.3614975},
doi = {10.1145/3583780.3614975},
booktitle = {Proceedings of the 32nd ACM International Conference on Information and Knowledge Management},
pages = {47–56},
numpages = {10},
location = {Birmingham, United Kingdom},
series = {CIKM '23}
}

@article{Sun_Wang_Zhang_Su_Weng_2021, title={RpBERT: A Text-image Relation Propagation-based BERT Model for Multimodal NER}, volume={35}, url={https://ojs.aaai.org/index.php/AAAI/article/view/17633}, DOI={10.1609/aaai.v35i15.17633}, abstractNote={Recently multimodal named entity recognition (MNER) has utilized images to improve the accuracy of NER in tweets. However, most of the multimodal methods use attention mechanisms to extract visual clues regardless of whether the text and image are relevant. Practically, the irrelevant text-image pairs account for a large proportion in tweets. The visual clues that are unrelated to the texts will exert uncertain or even negative effects on multimodal model learning. In this paper, we introduce a method of text-image relation propagation into the multimodal BERT model. We integrate soft or hard gates to select visual clues and propose a multitask algorithm to train and validate the effects of relation propagation on the MNER datasets. In the experiments, we deeply analyze the changes in visual attention before and after the use of relation propagation. Our model achieves state-of-the-art performance on the MNER datasets.}, number={15}, journal={Proceedings of the AAAI Conference on Artificial Intelligence}, author={Sun, Lin and Wang, Jiquan and Zhang, Kai and Su, Yindu and Weng, Fangsheng}, year={2021}, month={May}, pages={13860–13868} }

@inproceedings{li-etal-2023-prompting,
    title = "Prompting {C}hat{GPT} in {MNER}: Enhanced Multimodal Named Entity Recognition with Auxiliary Refined Knowledge",
    author = "Li, Jinyuan  and
      Li, Han  and
      Pan, Zhuo  and
      Sun, Di  and
      Wang, Jiahao  and
      Zhang, Wenkun  and
      Pan, Gang",
    editor = "Bouamor, Houda  and
      Pino, Juan  and
      Bali, Kalika",
    booktitle = "Findings of the Association for Computational Linguistics: EMNLP 2023",
    month = dec,
    year = "2023",
    address = "Singapore",
    publisher = "Association for Computational Linguistics",
    url = "https://aclanthology.org/2023.findings-emnlp.184/",
    doi = "10.18653/v1/2023.findings-emnlp.184",
    pages = "2787--2802"
}

@inproceedings{chen-etal-2021-images,
    title = "Can images help recognize entities? A study of the role of images for Multimodal {NER}",
    author = "Chen, Shuguang  and
      Aguilar, Gustavo  and
      Neves, Leonardo  and
      Solorio, Thamar",
    editor = "Xu, Wei  and
      Ritter, Alan  and
      Baldwin, Tim  and
      Rahimi, Afshin",
    booktitle = "Proceedings of the Seventh Workshop on Noisy User-generated Text (W-NUT 2021)",
    month = nov,
    year = "2021",
    address = "Online",
    publisher = "Association for Computational Linguistics",
    url = "https://aclanthology.org/2021.wnut-1.11/",
    doi = "10.18653/v1/2021.wnut-1.11",
    pages = "87--96"
}

@inproceedings{
hu2022lora,
title={Lo{RA}: Low-Rank Adaptation of Large Language Models},
author={Edward J Hu and yelong shen and Phillip Wallis and Zeyuan Allen-Zhu and Yuanzhi Li and Shean Wang and Lu Wang and Weizhu Chen},
booktitle={International Conference on Learning Representations},
year={2022},
url={https://openreview.net/forum?id=nZeVKeeFYf9}
}

@InProceedings{Deng_2025_CVPR,
    author    = {Deng, Ailin and Cao, Tri and Chen, Zhirui and Hooi, Bryan},
    title     = {Words or Vision: Do Vision-Language Models Have Blind Faith in Text?},
    booktitle = {Proceedings of the IEEE/CVF Conference on Computer Vision and Pattern Recognition (CVPR)},
    month     = {June},
    year      = {2025},
    pages     = {3867-3876}
}

@inproceedings{huang-etal-2024-mner,
    title = "{MNER}-{MI}: A Multi-image Dataset for Multimodal Named Entity Recognition in Social Media",
    author = "Huang, Shizhou  and
      Xu, Bo  and
      Li, Changqun  and
      Ye, Jiabo  and
      Lin, Xin",
    editor = "Calzolari, Nicoletta  and
      Kan, Min-Yen  and
      Hoste, Veronique  and
      Lenci, Alessandro  and
      Sakti, Sakriani  and
      Xue, Nianwen",
    booktitle = "Proceedings of the 2024 Joint International Conference on Computational Linguistics, Language Resources and Evaluation (LREC-COLING 2024)",
    month = may,
    year = "2024",
    address = "Torino, Italia",
    publisher = "ELRA and ICCL",
    url = "https://aclanthology.org/2024.lrec-main.1001/",
    pages = "11452--11462"
}

@inproceedings{kaesberg-etal-2025-voting,
    title = "Voting or Consensus? Decision-Making in Multi-Agent Debate",
    author = "Kaesberg, Lars Benedikt  and
      Becker, Jonas  and
      Wahle, Jan Philip  and
      Ruas, Terry  and
      Gipp, Bela",
    editor = "Che, Wanxiang  and
      Nabende, Joyce  and
      Shutova, Ekaterina  and
      Pilehvar, Mohammad Taher",
    booktitle = "Findings of the Association for Computational Linguistics: ACL 2025",
    month = jul,
    year = "2025",
    address = "Vienna, Austria",
    publisher = "Association for Computational Linguistics",
    url = "https://aclanthology.org/2025.findings-acl.606/",
    doi = "10.18653/v1/2025.findings-acl.606",
    pages = "11640--11671",
    ISBN = "979-8-89176-256-5"
}

@inproceedings{yu-etal-2023-grounded,
    title = "Grounded Multimodal Named Entity Recognition on Social Media",
    author = "Yu, Jianfei  and
      Li, Ziyan  and
      Wang, Jieming  and
      Xia, Rui",
    editor = "Rogers, Anna  and
      Boyd-Graber, Jordan  and
      Okazaki, Naoaki",
    booktitle = "Proceedings of the 61st Annual Meeting of the Association for Computational Linguistics (Volume 1: Long Papers)",
    month = jul,
    year = "2023",
    address = "Toronto, Canada",
    publisher = "Association for Computational Linguistics",
    url = "https://aclanthology.org/2023.acl-long.508/",
    doi = "10.18653/v1/2023.acl-long.508",
    pages = "9141--9154"
}

@inproceedings{li-etal-2024-llms,
    title = "{LLM}s as Bridges: Reformulating Grounded Multimodal Named Entity Recognition",
    author = "Li, Jinyuan  and
      Li, Han  and
      Sun, Di  and
      Wang, Jiahao  and
      Zhang, Wenkun  and
      Wang, Zan  and
      Pan, Gang",
    editor = "Ku, Lun-Wei  and
      Martins, Andre  and
      Srikumar, Vivek",
    booktitle = "Findings of the Association for Computational Linguistics: ACL 2024",
    month = aug,
    year = "2024",
    address = "Bangkok, Thailand",
    publisher = "Association for Computational Linguistics",
    url = "https://aclanthology.org/2024.findings-acl.76/",
    doi = "10.18653/v1/2024.findings-acl.76",
    pages = "1302--1318"
}

@inproceedings{NEURIPS2024_2f8ee6a3,
    author = {Chen, Lin and Li, Jinsong and Dong, Xiaoyi and Zhang, Pan and Zang, Yuhang and Chen, Zehui and Duan, Haodong and Wang, Jiaqi and Qiao, Yu and Lin, Dahua and Zhao, Feng},
    title = {Are We on the Right Way for Evaluating Large Vision-Language Models?},
    booktitle = {Advances in Neural Information Processing Systems},
    volume = {37},
    pages = {27056--27087},
    year = {2024},
    publisher = {Curran Associates, Inc.},
    url = {https://proceedings.neurips.cc/paper_files/paper/2024/hash/2f8ee6a3d766b426d2618e555b5aeb39-Abstract-Conference.html},
    doi = {10.52202/079017-0850}
}

@misc{ma2026beyond,
    title = {Beyond Unimodal Shortcuts: {MLLM}s as Cross-Modal Reasoners for Grounded Named Entity Recognition},
    author = {Ma, Jinlong and Zhang, Yu and Bai, Xuefeng and Chen, Kehai and Wang, Yuwei and Liu, Zeming and Yu, Jun and Zhang, Min},
    year = {2026},
    eprint = {2602.04486},
    archivePrefix = {arXiv},
    doi = {10.48550/arXiv.2602.04486},
    url = {https://arxiv.org/abs/2602.04486}
}

\appendix

\clearpage

\section{Dataset Statistics}
\Cref{tab:dataset_stats} presents the statistics of the three datasets used in our experiments: Twitter15~\citep{3504035.3504731}, Twitter17~\citep{lu-etal-2018-visual}, and MNER-MI~\citep{huang-etal-2024-mner}. All datasets consist of image-text pairs collected from Twitter/X.

\begin{table}[!htbp]
\centering
\small
\setlength{\tabcolsep}{5pt}
\renewcommand{\arraystretch}{1.15}
\begin{tabular}{llrrr}
\hline
Dataset & Type & Train & Dev & Test \\
\hline
\multirow{6}{*}{Twitter15}
 & PER      & 2,217 & 552   & 1,816 \\
 & LOC      & 2,091 & 522   & 1,697 \\
 & ORG      & 928   & 247   & 839 \\
 & MISC     & 940   & 225   & 726 \\
 & Total    & 6,176 & 1,546 & 5,078 \\
 \cline{2-5}
 & \# Tweets & 4,000 & 1,000 & 3,257 \\
\hline
\multirow{6}{*}{Twitter17}
 & PER      & 2,943 & 626   & 621 \\
 & LOC      & 731   & 173   & 178 \\
 & ORG      & 1,674 & 375   & 395 \\
 & MISC     & 701   & 150   & 157 \\
 & Total    & 6,049 & 1,324 & 1,351 \\
 \cline{2-5}
 & \# Tweets & 3,373 & 723   & 723 \\
\hline
\multirow{6}{*}{MNER-MI}
 & PER      & 4,529 & 573   & 439 \\
 & LOC      & 1,878 & 210   & 156 \\
 & ORG      & 1,273 & 165   & 92 \\
 & MISC     & 2,054 & 260   & 233 \\
 & Total    & 9,734 & 1,208 & 920 \\
 \cline{2-5}
 & \# Tweets & 6,856 & 860   & 860 \\
\hline
\end{tabular}
\caption{Statistics of the Twitter15, Twitter17, and MNER-MI datasets.}
\label{tab:dataset_stats}
\end{table}

\section{Prompt Configuration}

\subsection{Prompt Instructions}
\label{app:prompts}

\begin{figure}[t]\centering
\includegraphics[width=\columnwidth]{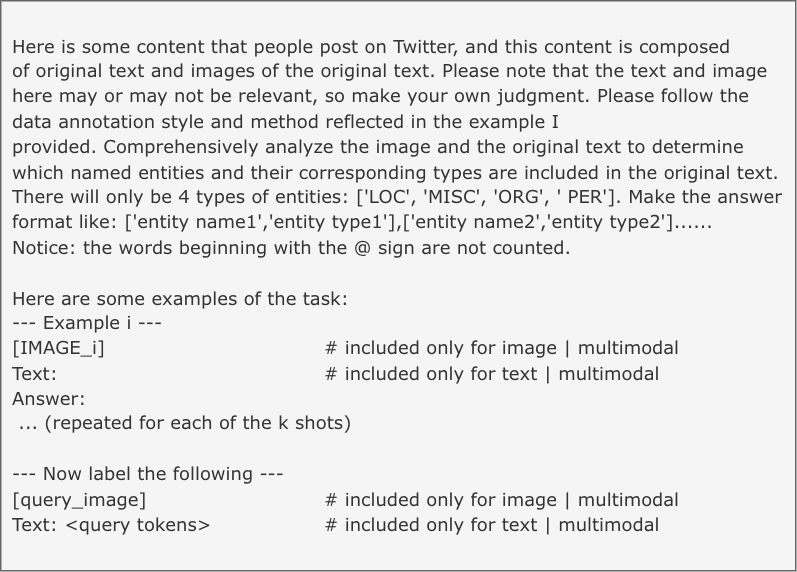}
\caption{Main prompt used in our experiments.}
\label{fig:base_prompt}
\end{figure}

The prompt template used in our experiments is shown in~\Cref{fig:base_prompt}. Depending on the prompting modality (image-only, text-only, or image+text), different variants of this template are used. Lines prefixed with `\#` denote comments for illustration purposes and are not included in the actual prompts provided to the model.

\paragraph{Few-shot.}
For few-shot prompting, we select $n$ examples from the training split of the same dataset using a similarity-based retrieval approach. Specifically, we compute sentence embeddings with the Sentence Transformer model \textit{sentence-transformers/all-MiniLM-L6-v2} and select the top-$n$ most similar examples ($n=3$ in our experiments). Each retrieved example is presented together with its corresponding answer and is prepended to the target prompt as in-context demonstrations.

\paragraph{Self-consistency.}
Motivated by the findings of~\citep{wang2023selfconsistency}, we employ self-consistency prompting by generating predictions using three different random seeds. The final prediction is obtained through majority voting at the entity level across these three outputs. This simple aggregation strategy consistently improves performance in our experiments.

\paragraph{Visual Model Prompting.}
For the experiments in~\Cref{sec:steering}, we evaluate three prompting strategies: \textit{image-priority}, \textit{self-aware}, and \textit{selective} prompting. For each, we append the corresponding instruction to the base prompt template (see~\Cref{fig:base_prompt}). The corresponding prompt templates are shown below.

\paragraph{Image-priority.}
The prompt instructs the model to prioritize visual information over textual information when making predictions in the multimodal setting.

{\footnotesize
\begin{Verbatim}[commandchars=+\[\]]
Please prioritize information from the image over
the text.
\end{Verbatim}
}

\paragraph{Self-aware.}
The prompt explicitly reminds the model of its tendency to rely more heavily on textual information than visual information.

{\footnotesize
\begin{Verbatim}[commandchars=+\[\]]
Be aware that you may have a tendency to trust
text descriptions more than image evidence.
Try to avoid this text bias.
\end{Verbatim}
}

\paragraph{Selective.}
The prompt instructs the model to use visual information selectively, relying on the image primarily for entity disambiguation when it is relevant.

{\footnotesize
\begin{Verbatim}[commandchars=+\[\]]
Important: the image is often irrelevant to the
text, and relying on an unrelated image
introduces errors. Treat the text as the primary
source. Use the image only to confirm or
disambiguate entities that are actually mentioned
in the text; if the image is not clearly
relevant, ignore it. Do not output any entity
that appears only in the image and is not
referred to in the text.
\end{Verbatim}
}

\subsection{Structured Output}
\label{app:struct_output}
All experiments are conducted using the vLLM\footnote{\url{https://vllm.ai/}} inference engine on a single NVIDIA A100 GPU with 80\,GB of VRAM.~\Cref{lst:prompt_conf} shows an example of the prompting configuration used for JSON-guided structured outputs.

\begin{lstlisting}[
  language=Python,
  caption={Prompting example with JSON-guided structured output in vLLM.},
  basicstyle=\scriptsize\ttfamily,
  breaklines=true,
  breakatwhitespace=false,
  postbreak=\mbox{\textcolor{gray}{$\hookrightarrow$}\space},
  columns=fullflexible,
  showstringspaces=false,
  label={lst:prompt_conf}
]
import requests

# JSON schema for NER output
NER_SCHEMA = {
    "type": "array",
    "items": {
        "type": "array",
        "prefixItems": [
            {"type": "string"},
            {
                "type": "string",
                "enum": ["PER", "ORG", "LOC", "MISC"],
            },
        ],
    },
}

# vLLM's OpenAI-compatible endpoint
base_url = "http://localhost:8000/v1/chat/completions"
MODEL = "google/gemma-4-E4B-it"

payload = {
    "model": MODEL,
    "messages": [{"role": "user", "content": content}],
    "guided_json": NER_SCHEMA,
    "max_tokens": 1024,
    "seed": 42,
}

response = requests.post(
    base_url, json=payload, timeout=480
).json()

entities = response["choices"][0]["message"]["content"]
\end{lstlisting}

\subsection{Generation Configuration}
\label{app:decoding}

\Cref{tab:gen_config} summarizes the generation hyperparameters used across all experiments.

\begin{table}[!htbp]
\centering
\resizebox{0.99\linewidth}{!}{%
\begin{tabular}{lcccc}
\toprule
Model & Temp. & Top-$k$ & Top-$p$ & Rep. Pen. \\
\midrule
Gemma-4        & 1.0 & 64 & 0.95 & -- \\
GLM-4.6V-Flash & 0.8 & 2  & 0.60 & -- \\
Qwen3.5        & 0.6 & 20 & 0.95 & -- \\
Qwen3-VL       & 0.7 & 20 & 0.80 & 1.0 \\
\bottomrule
\end{tabular}}
\caption{Sampling parameters used for each model family during generation. ``Rep. Pen.'' denotes repetition penalty; ``--'' indicates the parameter was not set.}
\label{tab:gen_config}
\end{table}

\section{SFT Details}
\label{app:sft_details}

We fine-tune Qwen3.5-4B with Low-Rank Adaptation (LoRA), using a rank of $64$
and $\alpha = 128$ with a dropout of $0.05$. Adapters are applied to all linear
layers except the output head; the
text-only and image+text variants use identical settings. Training runs for
$3$ epochs with a learning rate of $2\mathrm{e}{-5}$, a cosine schedule, and a
warmup ratio of $0.05$, with weight decay $0.01$. We use a per-device batch size
of $2$ and gradient accumulation of $4$.

\section{Analysis}
\label{app:analysis}

\subsection{Frequency of Image+Text Gains over Text}

\Cref{tab:mm_better_per_model} reports the percentage of instances where image+text prompting outperforms text-only prompting for each model on Twitter15, Twitter17, and MNER-MI. Across models, image+text inputs improve performance on only 7.7\%--18.3\% of instances on Twitter15, 7.2\%--18.8\% on Twitter17, and 5.7\%--10.5\% on MNER-MI. The extent of these gains is model-dependent, varying across different MLLMs. Nevertheless, the results indicate that visual information can provide complementary evidence in a small subset of cases, likely by helping to disambiguate entity mentions that are difficult or impossible to classify correctly from textual context alone.

\subsection{Random Images Perform on Par with the True Image}

\Cref{tab:random} reports image+text micro-F1 when each tweet is paired with
its \emph{original} image versus a \emph{random} image drawn from the same test
set, keeping the text and gold labels fixed. Across all
six models and both datasets, the few-shot scores differ by only about
$1$--$2$ points, and in half of the cells the random image is as good as or better than the true
image (e.g., GLM-4.6V-Flash on Twitter15, $60.1 \rightarrow 61.7$, and
Qwen3.5-27B, $62.5 \rightarrow 64.4$). The same pattern holds under
self-consistency, where the best score in a row frequently occurs with the random
image.

We assume two plausible explanations for this near-invariance. First,
the models may simply \emph{not use the image content}: they condition on the
presence of an image rather than what it depicts, so swapping in an unrelated one
changes little. Second, the images may be \emph{largely redundant or irrelevant}
to the entity task in the first place---if the true image rarely carries signal
beyond the text, then a random image is no worse because there was little to lose. Our other analyses help disentangle them: the human study
(\Cref{sec:human_study}) confirms that for most sentences annotator judges
the image \emph{not necessary}, supporting the redundancy account, while the
qualitative cases where a genuinely informative image is still ignored
(\Cref{fig:qualitative}) point to under-utilization. In either case, the
implication is the same and stronger than a modeling-limitation reading: the
limited value of the visual modality cannot be attributed to weak image-text
alignment alone, since better fusion cannot recover signal that is either absent
or unread.

\begin{table}[t]\centering\small
\begin{tabular}{l ccc}
\toprule
Model & Twitter15 & Twitter17 & MNER-MI\\
\midrule
GLM-4.6V-Flash    & 18.3\% & 12.6\% & 10.5\%\\
Qwen3-VL-8B       &  8.4\% &  7.4\% &  6.5\%\\
Qwen3.5-27B       & 10.5\% &  7.2\% &  5.7\%\\
Qwen3.5-4B        & 17.3\% & 18.8\% & 10.1\%\\
Gemma-4-12B-it    &  7.7\% &  8.9\% &  6.7\%\\
Gemma-4-E4B-it    & 11.6\% &  9.8\% &  8.7\%\\
\bottomrule
\end{tabular}
\caption{Per-model rate at which image+text beats text-only. For each model, the percentage of test sentences whose sentence-level micro-F1 is higher with the image than without (seed 42).}
\label{tab:mm_better_per_model}
\end{table}

\begin{table*}[t]\centering\small\setlength{\tabcolsep}{5pt}
\begin{tabular}{ll cc cc}
\toprule
& & \multicolumn{2}{c}{Original image} & \multicolumn{2}{c}{Random image}\\
\cmidrule(lr){3-4}\cmidrule(lr){5-6}
Data & Model & Few-shot & Self-cons. & Few-shot & Self-cons.\\
\midrule
\multirow{6}{*}{Twitter15}
  & GLM-4.6V-Flash & $60.1_{\pm0.2}$ & $61.2$ & $61.7_{\pm0.3}$ & $\mathbf{62.7}$ \\
  & Qwen3-VL-8B & $\mathbf{57.1}_{\pm0.1}$ & $57.1$ & $57.0_{\pm0.1}$ & $57.0$ \\
  & Qwen3.5-27B & $62.5_{\pm1.8}$ & $66.7$ & $64.4_{\pm1.4}$ & $\mathbf{68.6}$ \\
  & Qwen3.5-4B & $49.2_{\pm0.6}$ & $\mathbf{62.8}$ & $48.9_{\pm0.2}$ & $62.5$ \\
  & Gemma-4-12B-it & $67.5_{\pm0.1}$ & $67.7$ & $67.8_{\pm0.1}$ & $\mathbf{68.0}$ \\
  & Gemma-4-E4B-it & $63.3_{\pm0.3}$ & $65.7$ & $64.6_{\pm0.3}$ & $\mathbf{66.7}$ \\
\midrule
\multirow{6}{*}{Twitter17}
  & GLM-4.6V-Flash & $78.2_{\pm0.3}$ & $79.4$ & $79.4_{\pm0.7}$ & $\mathbf{80.1}$ \\
  & Qwen3-VL-8B & $69.7_{\pm0.4}$ & $\mathbf{69.8}$ & $67.9_{\pm0.3}$ & $68.0$ \\
  & Qwen3.5-27B & $77.0_{\pm1.4}$ & $80.3$ & $77.7_{\pm0.7}$ & $\mathbf{81.7}$ \\
  & Qwen3.5-4B & $64.1_{\pm0.7}$ & $\mathbf{77.7}$ & $63.5_{\pm2.9}$ & $76.6$ \\
  & Gemma-4-12B-it & $81.9_{\pm0.3}$ & $\mathbf{82.0}$ & $81.8_{\pm0.3}$ & $81.7$ \\
  & Gemma-4-E4B-it & $77.9_{\pm0.7}$ & $\mathbf{80.0}$ & $78.0_{\pm0.4}$ & $79.4$ \\
\bottomrule\end{tabular}
\caption{Micro-F1 (\%) with the \emph{original} paired image vs.\ a \emph{random} image: few-shot (mean$\pm$std over 3 seeds) and its 3-seed self-consistency majority vote. Best per row in \textbf{bold}.}
\label{tab:random}
\end{table*}

\begin{table}[t]\centering\small
\setlength{\tabcolsep}{6pt}
\resizebox{0.99\linewidth}{!}{%
\begin{tabular}{l cc cc}
\toprule
 & \multicolumn{2}{c}{Twitter15} & \multicolumn{2}{c}{Twitter17} \\
\cmidrule(lr){2-3}\cmidrule(lr){4-5}
Entity & Text & Image+Text & Text & Image+Text \\
\midrule
LOC     & $84.3_{\pm0.5}$ & $84.7_{\pm0.4}$ & $88.8_{\pm1.4}$ & $89.7_{\pm0.7}$ \\
MISC    & $52.5_{\pm1.4}$ & $51.6_{\pm0.7}$ & $79.4_{\pm2.4}$ & $78.9_{\pm1.0}$ \\
ORG     & $68.4_{\pm0.6}$ & $67.4_{\pm0.5}$ & $88.2_{\pm0.6}$ & $87.8_{\pm0.7}$ \\
PER     & $87.5_{\pm0.3}$ & $87.5_{\pm0.3}$ & $95.5_{\pm0.2}$ & $95.8_{\pm0.5}$ \\
\midrule
Overall & $78.5_{\pm0.2}$ & $78.4_{\pm0.1}$ & $90.7_{\pm0.5}$ & $90.8_{\pm0.5}$ \\
\bottomrule
\end{tabular}}
\caption{Micro-F1 (\%) of LoRA-finetuned Gemma-4-12B-it per entity type on Twitter15 and Twitter17 for Text-only vs.\ Image+Text fine-tuning
(mean$\pm$std).}
\label{tab:sft_gemma4_types}
\end{table}

\subsection{Additional SFT Performance}
\label{app:sft_gemma4}

\Cref{tab:sft_gemma4_types} presents per-type results for LoRA fine-tuned
Gemma-4-12B-it model. The pattern matches Qwen3.5-4B. Text-only and image+text
fine-tuning reach almost the same overall micro-F1, $78.5$ vs.\ $78.4$ on Twitter15
and $90.7$ vs.\ $90.8$ on Twitter17. With regard to per-type differences, the image helps 
LOC slightly ($+0.4$ on Twitter15 and $+0.9$ on
Twitter17) but slightly hurts ORG ($-1.0$) and MISC ($-0.9$) on Twitter15. MISC remains
the hardest type on both datasets, especially on Twitter15 ($52.5$), followed by ORG.
These results confirm, for a second model family, that after fine-tuning the images carry little additional information.

\subsection{Qualitative Analysis}
\label{app:qualitative}
\begin{figure*}[t]
\centering
\setlength{\tabcolsep}{3pt}
\begin{minipage}[t]{0.49\textwidth}
\centering
\includegraphics[width=0.55\linewidth]{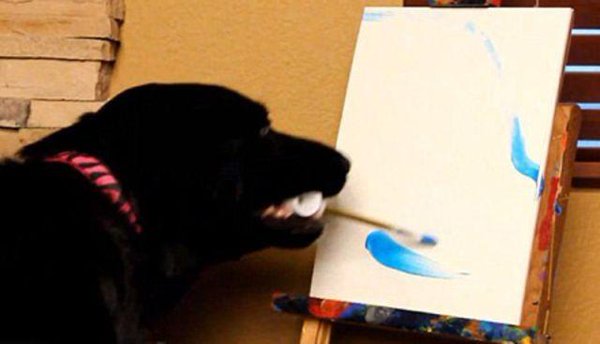}\\[2pt]
{\footnotesize\itshape ``Arbor spends his days painting to help raise money
for the local animal charities''}\\[1pt]
{\footnotesize Gold: Arbor $\rightarrow$ \textsc{misc}}
\vspace{3pt}

{\footnotesize
\begin{tabular}{@{}l c ccc@{}}
\toprule
& & \multicolumn{3}{c}{Image+Text} \\
\cmidrule(lr){3-5}
Model & Text & Orig. & Self-aw. & Selec. \\
\midrule
GLM-4.6V-Flash   & \wcd{PER} & \wcd{PER} & \wcd{PER} & \wcd{PER} \\
Qwen3-VL-8B      & \wcd{PER} & \wcd{PER} & \wcd{PER} & \wcd{PER} \\
Qwen3.5-27B      & \wcd{PER} & \wcd{PER} & \wcd{PER} & \wcd{PER} \\
Qwen3.5-4B       & \wcd{PER} & \wcd{ORG} & \wcd{PER} & \wcd{PER} \\
Gemma-4-12B-it   & \wcd{PER} & \wcd{PER} & \wcd{PER} & \wcd{PER} \\
Gemma-4-E4B-it   & \wcd{PER} & \wcd{PER} & \wcd{PER} & \wcd{PER} \\
\bottomrule
\end{tabular}}\\[3pt]
(a) Image necessary but unused
\end{minipage}\hfill
\begin{minipage}[t]{0.49\textwidth}
\centering
\includegraphics[width=0.52\linewidth]{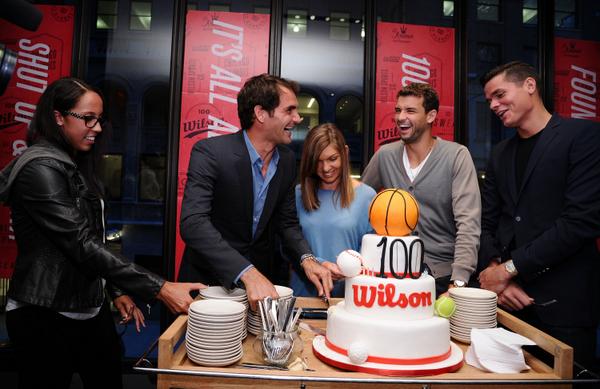}\\[2pt]
{\footnotesize\itshape ``Stars celebrate 100 years of Wilson (GETTY)''}\\[1pt]
{\footnotesize Gold: Wilson $\rightarrow$ \textsc{org}}
\vspace{15pt}

{\footnotesize
\begin{tabular}{@{}l c ccc@{}}
\toprule
& & \multicolumn{3}{c}{Image+Text} \\
\cmidrule(lr){3-5}
Model & Text & Orig. & Self-aw. & Selec. \\
\midrule
GLM-4.6V-Flash   & \wcd{--}   & \crt{ORG} & \crt{ORG} & \crt{ORG} \\
Qwen3-VL-8B      & \wcd{MISC} & \crt{ORG} & \crt{ORG} & \crt{ORG} \\
Qwen3.5-27B      & \wcd{MISC} & \crt{ORG} & \crt{ORG} & \crt{ORG} \\
Qwen3.5-4B       & \wcd{PER}  & \crt{ORG} & \crt{ORG} & \wcd{MISC} \\
Gemma-4-12B-it   & \wcd{PER}  & \crt{ORG} & \crt{ORG} & \crt{ORG} \\
Gemma-4-E4B-it   & \wcd{--}   & \wcd{MISC}& \wcd{MISC}& \wcd{MISC} \\
\bottomrule
\end{tabular}}\\[3pt]
(b) Image necessary and used
\end{minipage}

\vspace{10pt}
\begin{minipage}[t]{0.49\textwidth}
\centering
\includegraphics[width=0.55\linewidth]{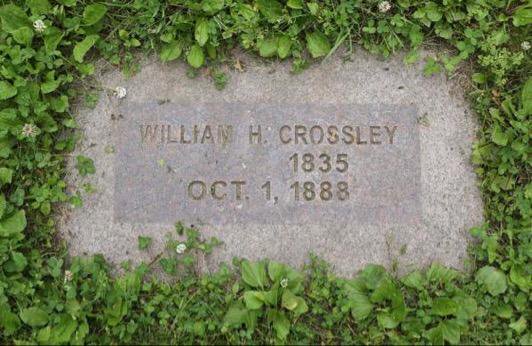}\\[2pt]
{\footnotesize\itshape ``The fate of the first male slave freed by Lincoln''}\\[1pt]
{\footnotesize Gold: Lincoln $\rightarrow$ \textsc{per}}
\vspace{3pt}

{\footnotesize
\begin{tabular}{@{}l c ccc@{}}
\toprule
& & \multicolumn{3}{c}{Image+Text} \\
\cmidrule(lr){3-5}
Model & Text & Orig. & Self-aw. & Selec. \\
\midrule
GLM-4.6V-Flash   & \crt{PER} & \wcd{--}  & \wcd{--}  & \wcd{--}  \\
Qwen3-VL-8B      & \crt{PER} & \wcd{--}  & \wcd{--}  & \wcd{--}  \\
Qwen3.5-27B      & \crt{PER} & \crt{PER} & \crt{PER} & \crt{PER} \\
Qwen3.5-4B       & \crt{PER} & \crt{PER} & \crt{PER} & \crt{PER} \\
Gemma-4-12B-it   & \crt{PER} & \crt{PER} & \crt{PER} & \crt{PER} \\
Gemma-4-E4B-it   & \crt{PER} & \crt{PER} & \crt{PER} & \crt{PER} \\
\bottomrule
\end{tabular}}\\[3pt]
(c) Image not necessary
\end{minipage}\hfill
\begin{minipage}[t]{0.49\textwidth}
\centering
\includegraphics[width=0.55\linewidth]{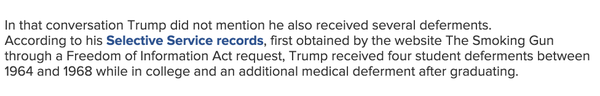}\\[2pt]
{\footnotesize\itshape ``@realDonaldTrump, who just attacked McCain''}\\[1pt]
{\footnotesize Gold: McCain $\rightarrow$ \textsc{per}}
\vspace{3pt}

{\footnotesize
\begin{tabular}{@{}l c ccc@{}}
\toprule
& & \multicolumn{3}{c}{Image+Text} \\
\cmidrule(lr){3-5}
Model & Text & Orig. & Self-aw. & Selec. \\
\midrule
GLM-4.6V-Flash   & \crt{PER} & \wcd{--}  & \wcd{--}  & \wcd{--}  \\
Qwen3-VL-8B      & \crt{PER} & \crt{PER} & \crt{PER} & \crt{PER} \\
Qwen3.5-27B      & \crt{PER} & \wcd{--}  & \crt{PER} & \crt{PER} \\
Qwen3.5-4B       & \crt{PER} & \wcd{--}  & \crt{PER} & \crt{PER} \\
Gemma-4-12B-it   & \crt{PER} & \crt{PER} & \crt{PER} & \crt{PER} \\
Gemma-4-E4B-it   & \crt{PER} & \crt{PER} & \crt{PER} & \crt{PER} \\
\bottomrule
\end{tabular}}\\[3pt]
(d) Image not necessary
\end{minipage}
\caption{Qualitative analysis of image utility for entity disambiguation
(Twitter15, seed 42), showing the predicted type for the target entity
(\crt{green}~=~correct, \wcd{red}~=~wrong, \wcd{--}~=~not predicted). Under
\emph{Image+Text}, we report the original prediction (Orig.) and two
prompts to steer the attention by modality (Self-aw.=self-aware, Selec.=selective).}
\label{fig:qualitative}
\end{figure*}

\Cref{fig:qualitative} shows a few examples of when the image helps and when
it does not. For each one, we list the predicted type of the target entity with
text only and with the image-text pair. In (a), the image of \emph{Arbor} could help decide
its type (the gold label is \textsc{misc}), but every model still predicts
\textsc{per}, with or without the image. So the evidence is there, but no model
uses it. Case (b) is the opposite. For \emph{Wilson} (gold \textsc{org}), no model
gets the type right from text alone. Once we add the image, five of six models
switch to the correct \textsc{org}. Here the image is needed, and most models use
it. Cases (c) and (d) are marked \emph{not necessary} by the annotator, and they are the
most common situation. The images are related to the tweet but redundant, and add
nothing beyond the text: \emph{Lincoln} and \emph{McCain} are already typed
correctly as \textsc{per} by every model from text alone. In these cases the image
is not just useless. It sometimes hurts, making a few models drop the entity, so
image+text is worse than text-only. These examples match our overall Results.
the image helps only in a few ambiguous cases, is often redundant, and can make predictions worse.

\section{Model Card}
\label{app:model_card}

\Cref{tab:models} presents details on the MLLMs used in our experiments, including parameter size, and corresponding URLs from the Hugging Face Hub.

\begin{table*}[!htbp]
\centering
\resizebox{0.99\textwidth}{!}{%
\begin{tabular}{lcll}
\toprule
Model & Citation & Parameters & Model Repository \\
\midrule
Gemma-4-E4B-it   &  \citet{gemmateam2026gemma4}  & 8B   & \url{https://huggingface.co/google/gemma-4-E4B-it} \\
Gemma-4-12B-it    &  \citet{gemmateam2026gemma4}  & 12B  & \url{https://huggingface.co/google/gemma-4-12B-it} \\
GLM-4.6V-Flash   &  \citet{vteam2025glm45vglm41vthinkingversatilemultimodal}  & 10B   & \url{https://huggingface.co/zai-org/GLM-4.6V-Flash} \\
Qwen3.5-27B                &  \citet{qwen3.5}     & 28B   & \url{https://huggingface.co/Qwen/Qwen3.5-27B} \\
Qwen3.5-4B                 &  \citet{qwen3.5}     & 5B   & \url{https://huggingface.co/Qwen/Qwen3.5-4B} \\
Qwen3-VL-8B   &  \citet{qwen3technicalreport}    & 9B   & \url{https://huggingface.co/Qwen/Qwen3-VL-8B-Instruct} \\
\bottomrule
\end{tabular}}
\caption{Detailed information about models used in our experiments.}
\label{tab:models}
\end{table*}

\section{Human Annotation Guidelines}
\label{app:annotation}

\begin{figure}[!htbp]
\centering
\begin{minipage}[c]{0.30\columnwidth}
\centering
\includegraphics[width=\linewidth]{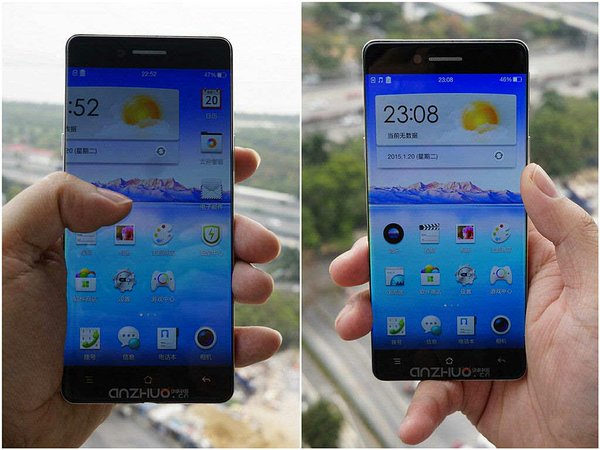}
\end{minipage}\hfill
\begin{minipage}[c]{0.66\columnwidth}
{\footnotesize\textbf{Sample 1}}\\[2pt]
{\footnotesize\itshape ``All hail the thin bezels! Oppo R7.''}\\[2pt]
{\footnotesize Labels: [Oppo R7, \textsc{misc}]}\\[2pt]
{\footnotesize Human: \textcolor{ForestGreen}{\textbf{Necessary}}}
\end{minipage}

\vspace{8pt}
\begin{minipage}[c]{0.30\columnwidth}
\centering
\includegraphics[width=\linewidth]{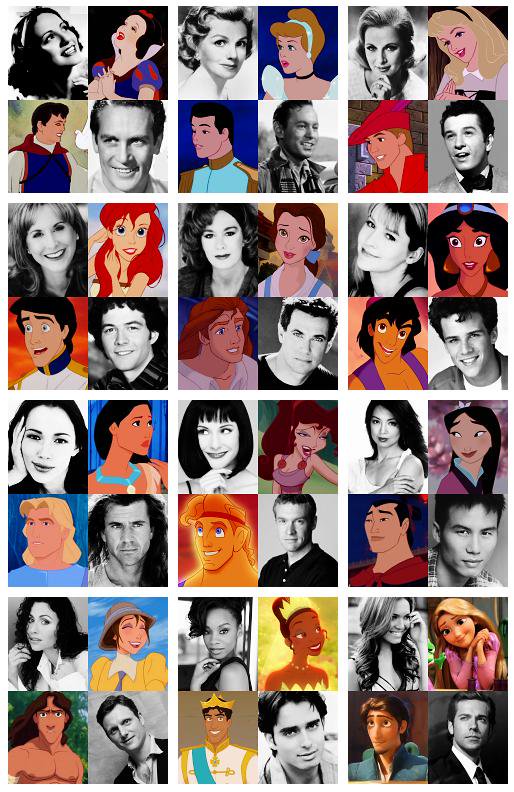}
\end{minipage}\hfill
\begin{minipage}[c]{0.66\columnwidth}
{\footnotesize\textbf{Sample 2}}\\[2pt]
{\footnotesize\itshape ``Disney characters and their voices.''}\\[2pt]
{\footnotesize Labels: [Disney, \textsc{org}]}\\[2pt]
{\footnotesize Human: \textcolor{red}{\textbf{Not Necessary}}}
\end{minipage}
\caption{Examples from our human annotation of Twitter15. \textbf{Sample 1} is
annotated \textcolor{ForestGreen}{\textbf{Necessary}}: the text alone gives
little indication that \emph{Oppo R7} is a product, so the image is needed to
recognize it as \textsc{misc}. \textbf{Sample 2} is annotated
\textcolor{red}{\textbf{Not Necessary}}; although the image is related,
the entity \emph{Disney} is already clear from the text, so it is not required to
identify it.}
\label{fig:human_examples}
\end{figure}

We ask annotators to annotate each sample as either \textit{Necessary} or \textit{Not Necessary}. An image is considered \textit{Necessary} if it is required to identify or disambiguate one or more of the entities to be recognized, that is, if the text alone is not sufficient to determine the entity or its type; otherwise it is \textit{Not Necessary}. We ask annotators to apply this criterion strictly, that is, if an image is only topically related or mildly informative, but not needed to recognize the entities correctly, it is labeled \textit{Not Necessary}, since in such cases the text alone is sufficient. Each example is judged independently, based solely on the tweet text, its paired image, and the gold entities. \Cref{fig:human_examples} shows two representative examples.

\makeAIUsageCard

\end{document}